\documentclass[conference]{IEEEtran}
\IEEEoverridecommandlockouts
\usepackage{cite}
\usepackage{amsmath,amssymb,amsfonts}
\usepackage{algorithmic}
\usepackage{graphicx}
\usepackage{enumitem}
\usepackage{textcomp}
\usepackage{xcolor}
\usepackage{booktabs}
\usepackage[table]{xcolor}
\usepackage{url}
\definecolor{underconnGray}{gray}{0.92}
\def\BibTeX{{\rm B\kern-.05em{\sc i\kern-.025em b}\kern-.08em
    T\kern-.1667em\lower.7ex\hbox{E}\kern-.125emX}}
\begin{document}

\title{How Humans Search the Scientific Landscape: Exploration, Impact, and Lessons for \\Autonomous AI Scientists
}

\author{
\IEEEauthorblockN{Qinwen Ge, Tina Memarnishvili, and Tyler Derr}
\IEEEauthorblockA{
\textit{Vanderbilt University} \\
Nashville, TN, USA \\
\{qinwen.ge, tinatin.memarnishvili, tyler.derr\}@vanderbilt.edu
}
}

\maketitle

\begin{abstract}
As AI systems progress from solving researcher-specified problems toward autonomous scientific inquiry, a fundamental challenge emerges: what should an AI scientist choose to work on? More autonomous systems must decide not only how to pursue problems, but which to pursue, what prior knowledge to build on, and how to allocate effort across established and underexplored directions.
We study human science as an empirical starting point. Using large-scale publication data, we construct semantic and topological representations of the scientific knowledge landscape from text embeddings and citation networks. We examine where the community concentrates or expands its effort, how researchers navigate this landscape over their careers, and how work in different regions is received and influences future science. We find a systematic tension between conventional attention and disruptive influence. Research entering less-developed semantic regions tends to receive fewer citations while exhibiting slightly greater disruption.
Likewise, work drawing on less-connected parts of prior knowledge receives less citation attention but greater disruption.
The work receiving the most recognition is thus not necessarily that which most alters subsequent research. For autonomous AI scientists, short-term signals of value may favor established directions, risking convergence on well-developed areas rather than sustaining the exploration that has characterized human scientific progress.
Together, we characterize how human science allocates attention, explores knowledge, and reshapes the landscape inherited by future researchers. We argue that these patterns provide an empirical foundation for increasingly open-ended AI scientists deciding what to investigate and what scientific context to draw upon, while establishing a framework for comparing human, hybrid human–AI, and autonomous AI scientific search. Our code is available at \url{https://github.com/GeQinwen/Scientific-Landscape}.
\end{abstract}


\section{Introduction}
\begin{figure}[t]
    \centering
    \includegraphics[width=\columnwidth]{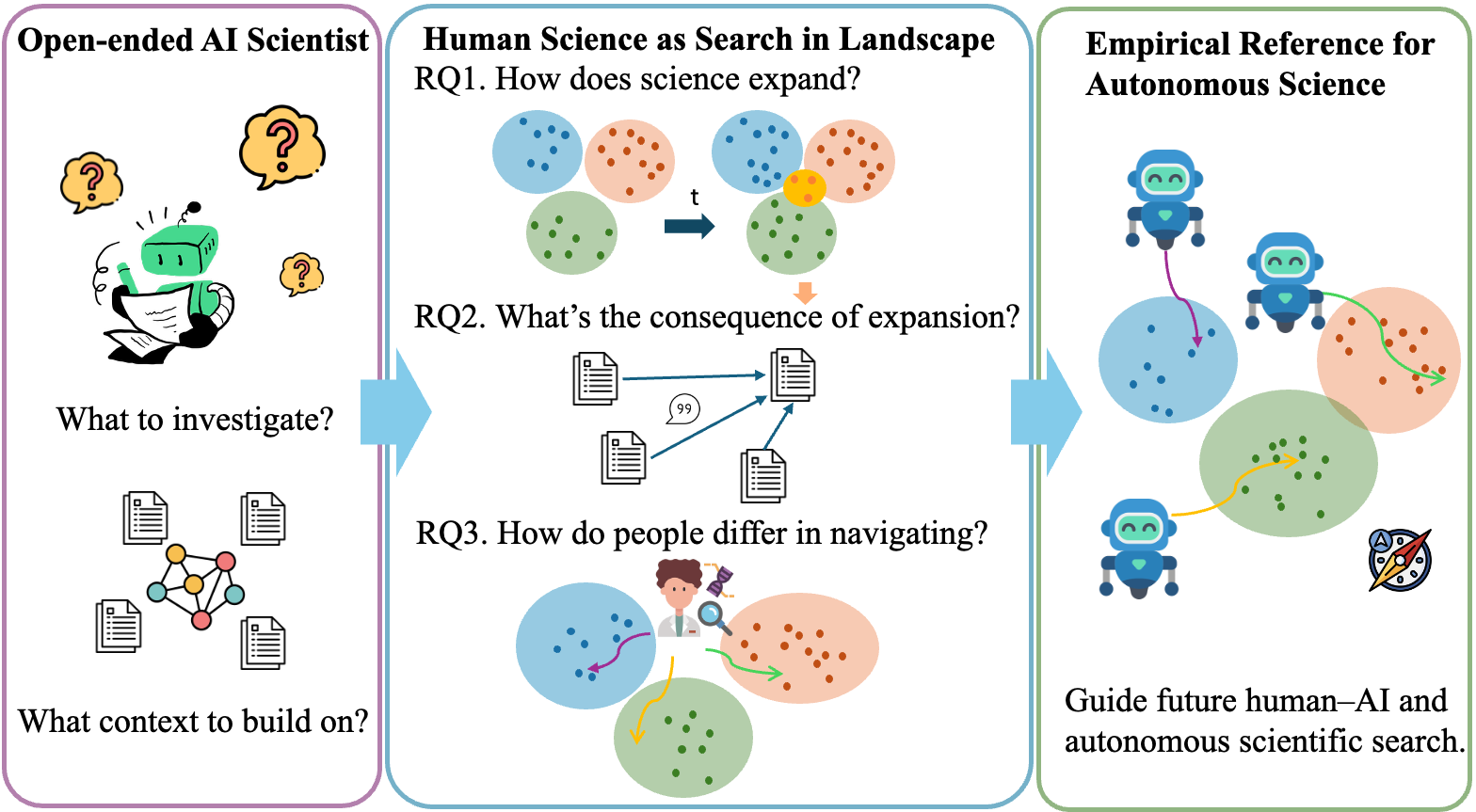}
    \vspace{-2.75ex}
\caption{Overview of our framework for informing open-ended AI scientists through the study of human scientific search. Using semantic and citation-topological representations of the scientific landscape, we investigate how science expands (RQ1), how exploration relates to recognition and disruptive influence (RQ2), and how researchers differ in their search trajectories (RQ3). Together, these analyses provide an empirical reference for designing and evaluating future human–AI and autonomous scientific search.}
\vspace{-3ex}
    \label{fig:overview}
\end{figure}

AI systems are progressing from tools for individual scientific tasks toward agents that execute increasingly complete research workflows~\cite{lu2024ai,yamada2025ai,schmidgall2025agent,gottweis2026accelerating,ge2026autokd}. Yet conducting research once a direction is given is different from deciding what should be investigated. Most current systems still operate within human-specified research boundaries, although recent systems increasingly relax them~\cite{jin2026toward,chen2026toward,zhao2026autonomous,agarwal2026autodiscovery}. As this choice transfers to autonomous systems, direction-setting matters beyond any single project. Populations of agents repeatedly choosing what to pursue determine how scientific effort is distributed across possible directions.

Which directions such systems pursue depends partly on the scientific context made available to them, and repeated agents sharing models, retrieval mechanisms, and objectives may therefore search similar regions. Recent evidence already finds substantially greater concentration among AI-generated research ideas than among comparable human research~\cite{tang2026narrow}. Yet evaluating individual proposals for novelty or quality cannot tell us what distribution repeated search produces. Before designing open-ended scientific search, we therefore need to understand the structure of research allocation itself. Human science is not an optimal policy, but it provides the only large-scale historical record in which repeated direction choices and their subsequent consequences can be observed~\cite{fortunato2018science,foster2015tradition}.

As shown in Figure~\ref{fig:overview}, we study this historical process as \emph{scientific search} over an evolving knowledge landscape. Using large-scale publication data, we characterize where research is positioned relative to prior science through complementary semantic and citation-topological representations, constructed using only knowledge available before each contribution. This leads to an overarching question:

\emph{How does human science search an evolving knowledge landscape, and what can these patterns tell us about the design and evaluation of increasingly open-ended AI scientists?}

\noindent\textbf{Research questions.} 
We decompose this overarching question into three complementary empirical research questions:
\begin{itemize}[leftmargin=0pt,itemindent=0.5em]
    \setlength{\itemsep}{3pt}
    \setlength{\parskip}{0pt}
    \setlength{\parsep}{0pt}
    \item[] \parshape=2 0pt \linewidth 1em \dimexpr\linewidth-1em\relax
    \textbf{RQ1.} \textbf{Scientific search and evolution.}
    How is scientific effort distributed across the existing knowledge landscape, and how does that distribution evolve as science expands?

    \item[] \parshape=2 0pt \linewidth 1em \dimexpr\linewidth-1em\relax
    \textbf{RQ2.} \textbf{Search and scientific consequence.}
    How are semantic position and citation-topological context associated
    with conventional recognition and disruptive influence?

    \item[] \parshape=2 0pt \linewidth 1em \dimexpr\linewidth-1em\relax
    \textbf{RQ3.} \textbf{Heterogeneous scientific search.}
    How do individual researchers differ in navigating the knowledge
    landscape, and how do these heterogeneous trajectories relate to
    collective scientific expansion?
\end{itemize}

Our results reveal a consistent structure across these questions.
For \textbf{RQ1}, previously underdeveloped regions receive disproportionate
future activity, showing that scientific search does not simply reproduce its
existing concentration. For \textbf{RQ2}, work in semantically sparser regions
receives less citation recognition on average while exhibiting only a modest
shift toward greater disruption; this recognition--disruption divergence is
substantially stronger in citation topology, where work drawing on
under-connected prior knowledge receives less recognition yet is more
disruptive. For \textbf{RQ3}, researchers follow heterogeneous trajectories
through the landscape, and these trajectories are differentially represented
across stages of regional expansion rather than reflecting a single common
search pattern.

Together, these patterns provide an empirical reference for increasingly open-ended AI science rather than a policy for agents to imitate. They show that exploration and conventional recognition need not align, and that aggregate scientific search emerges from heterogeneous choices over scientific contexts.
We characterize how human science has searched its knowledge landscape and provide complementary semantic and citation-topological measurements to examine whether future human–AI and autonomous scientific ecosystems reproduce, amplify, or depart from these patterns.

\section{AI Scientists and the Problem of \\Scientific Search}
\label{sec:related}

\noindent\textbf{From bounded agents to scientific search.} Current AI scientists automate increasingly large portions of research while usually retaining an externally specified boundary. Agent Laboratory develops a human-provided idea~\cite{schmidgall2025agent}, the AI Co-Scientist searches toward scientist-specified objectives~\cite{gottweis2026accelerating}, and even increasingly open-ended systems typically begin from a supplied dataset or scientific environment~\cite{ge2026autokd,zhao2026autonomous,agarwal2026autodiscovery}. As these boundaries relax, the scientific context available to the agent remains a constraint. Systems such as SciMON and MOOSE-Chem explicitly search prior literature for inspirations before generating hypotheses~\cite{wang2024scimon,yang2025moosechem}. Beyond grounding generation~\cite{ni2026towards}, retrieval in
open-ended science partly determines which research directions
are visible. Scientific autonomy consequently involves both choosing where to search and choosing which prior knowledge defines that search space.

\noindent\textbf{From individual ideas to population-level search.} This distinction becomes consequential when research generation is repeated at scale. Previous works\cite{tang2026narrow} show that ideas generated across multiple research-agent frameworks and language models are substantially more concentrated than comparable human research and remain unusually close to their seed literature. Thus, individually plausible or novel ideas can still produce a collectively narrow search process. Most current evaluations, however, score proposals one at a time for properties such as novelty, feasibility, or future realization~\cite{si2025can,liu2026hindsight}. Such evaluations cannot determine whether repeated generation and selection redistribute scientific effort across the landscape or repeatedly return to the same regions. Open-ended scientific autonomy therefore creates a population-level \emph involving both the quality of individual ideas and the distribution induced by repeated search.

\noindent\textbf{From search allocation to search policy.} Where agents search also depends on what they are rewarded for and whether different agents follow different search strategies. A system optimized for a single measurable signal may systematically favor some regions of the landscape over others; work on open-ended search has long emphasized that fixed-objective optimization can produce behavior very different from maintaining novelty or diversity~\cite{lehman2011abandoning}. Likewise, a population of agents sharing models, retrieval mechanisms, and objectives may converge on similar search behavior. For increasingly open-ended AI science, we must consider how repeated search allocates effort across the landscape, what scientific consequences are associated with different positions and contexts, and whether collective exploration depends on heterogeneous search trajectories.

\noindent\textbf{Human science as an empirical baseline.} Human science is not an optimal search policy, but it provides a large-scale historical record in which allocation, scientific consequence, and researcher heterogeneity can be observed together. Science-of-science research has studied conventional versus innovative strategies~\cite{foster2015tradition}, atypical
recombination of prior knowledge~\cite{uzzi2013atypical}, disruptive
influence~\cite{funk2017dynamic,wu2019large}, researchers' movement across
topics over their careers~\cite{zeng2019increasing}, and how the distribution
of research effort shapes which discoveries are pursued or
overlooked~\cite{sourati2023accelerating}. We build on these lines of work but
shift the unit of analysis to an evolving search landscape, treating these
dimensions as linked components of a collective scientific search process.
Section~\ref{sec:preliminaries} develops the measurements used to study this
process.

\section{Measuring Scientific Search}
\label{sec:preliminaries}

Scientific search is not directly observable from publications alone. To study how science allocates effort across possible directions, we need to characterize both \emph{where} new work appears relative to existing knowledge and \emph{what prior knowledge} surrounds it when it appears. We therefore represent scientific search through two complementary views: a semantic landscape derived from paper text and a citation-topological view of the prior knowledge associated with each contribution. When characterizing search, all measurements are backward-looking: a paper is positioned only relative to science available before its publication, so later developments cannot make an initially exploratory contribution appear conventional in hindsight. We separately measure subsequent scientific consequences through recognition and disruption.

\noindent\textbf{Data and analytic universe.}
We build on SciSciNet-v2~\cite{lin2023sciscinet}, a large-scale science-of-science dataset reconstructed from OpenAlex that links publications, authors, fields, and citation relations. The full resource contains approximately 250 million papers, 2.5 billion citation edges, and 100 million authors, together with 768-dimensional text embeddings for roughly 111 million papers with available textual representations. After restricting to research-oriented documents published between 1990 and 2024, excluding retracted records, and requiring the metadata needed for our analyses, our common analytic universe contains approximately 82.9 million papers. We use the accompanying citation network, author links, field assignments, citation-impact measures, and disruption scores to construct the semantic, topological, and researcher-level measurements used throughout the paper. Full details on acquisition, filtering, coverage, and variable provenance are provided in the Appendix.

\subsection{Two Views of Scientific Search}

\subsubsection{Semantic Position in the Knowledge Landscape}
\label{sec:semantic-position}

Our first view represents the literature as a geometric knowledge landscape in which intellectual proximity is approximated by proximity between scientific document embeddings. Because the raw embeddings are strongly anisotropic, we first $\ell_2$-normalize each 768-dimensional vector, subtract the corpus mean unit vector, and normalize the residual again. We then project the resulting representations to 50 dimensions using PCA fitted on a random sample of 200,000 papers, followed by a final $\ell_2$ normalization. Let $\mathbf{z}_i$ denote the resulting representation of paper $i$.

To characterize how developed the surrounding semantic territory was when a paper appeared, we define its backward-looking semantic sparsity as \begin{equation} S_i = \frac{1}{k} \sum_{j \in \mathcal{N}_{k}^{<t_i}(i)} \left(1-\cos(\mathbf{z}_i,\mathbf{z}_j)\right), \end{equation} where $\mathcal{N}_{k}^{<t_i}(i)$ contains the $k$ nearest papers published strictly before focal paper $i$. Higher $S_i$ indicates that the focal paper lies farther from its nearest predecessors and therefore enters a less-developed part of the semantic landscape; lower $S_i$ indicates that it appears within more densely populated semantic territory. Because only prior papers define $\mathcal{N}_{k}^{<t_i}(i)$, subsequent work cannot make an initially sparse paper appear dense in hindsight.

This semantic representation supports analyses at multiple scales. At the paper level, $S_i$ describes how far a contribution lies from prior work. At the regional level, aggregating papers in the same semantic space allows us to study how scientific activity redistributes across the landscape over time. The same backward-looking position also provides a common basis for tracking where individual researchers publish over their careers.

\subsubsection{Scientific Context in Citation Topology}
\label{sec:local-context}

A paper's position in semantic space captures how far it lies from prior work, but distance alone does not describe the structure of the scientific context from which it emerges. Two papers may be equally distant from existing work while being situated near very different configurations of prior knowledge: one may lie beside a densely interconnected body of literature, while another may lie near papers that have rarely been connected through citation. We characterize the local context surrounding each focal paper using both semantic and citation structure.

For each focal paper $i$, we identify its $K=10$ nearest semantic neighbors among papers published before $i$. We treat these papers as the focal paper's prior semantic neighborhood, denoted $\mathcal{N}_K(i)$, and characterize this neighborhood using six complementary features.

\paragraph{Semantic novelty}
Whereas semantic sparsity in Section~\ref{sec:semantic-position} measures the average distance from a focal paper to its prior semantic neighborhood, semantic novelty captures its distance to the single most similar predecessor. We define
\begin{equation}
N_i = \min_{j \in \mathcal{N}_K(i)}
\left(1-\cos(\mathbf{z}_i,\mathbf{z}_j)\right).
\end{equation}
Larger $N_i$ indicates that even the closest prior work is semantically distant from the focal paper.

\paragraph{Under-connectedness}
Under-connectedness measures how weakly connected the focal paper's semantic neighbors are to one another in the historical citation network. Let $c_i$ denote the number of observed citation links among the $K$ neighbors. We define
\begin{equation}
U_i = 1 - \frac{c_i}{\binom{K}{2}},
\end{equation}
so that larger $U_i$ indicates that the prior works surrounding paper $i$ are less connected to one another.

\paragraph{Boundaryness}
Boundaryness measures whether a paper lies between rather than within semantic regions by comparing its distances to its two nearest semantic centroids. Let $d_{i,1} \le d_{i,2}$ denote these distances. We define
\begin{equation}
    B_i = \frac{d_{i,1}}{d_{i,2}}.
\end{equation}
Because $B_i \in [0,1]$, values closer to $1$ indicate that the paper is approximately equidistant from two semantic regions and therefore lies nearer a semantic boundary, whereas smaller values indicate that it lies more clearly within one region.

\paragraph{Branch-tip position}
We construct a minimum-spanning tree over semantic regions and identify whether the region containing paper $i$ lies at a terminal node of this semantic backbone. Let $c(i)$ denote the semantic region containing paper $i$, let $\mathcal{T}$ denote the minimum-spanning tree over region centroids, and let $p(c)$ denote the unique region adjacent to a terminal region $c$. We define
\begin{equation}
    T_i =
    \mathbf{1}\!\left[
        \deg_{\mathcal{T}}(c(i)) = 1
        \;\land\;
        \bar{t}_{c(i)} > \bar{t}_{p(c(i))}
    \right],
\end{equation}
where $\bar{t}_{c}$ is the mean publication year of papers in region $c$. Thus, $T_i=1$ when the focal paper lies in a terminal semantic region that is newer than the region to which it is attached, capturing an emerging branch at the edge of the semantic landscape.

\paragraph{Local persistence}
Local persistence uses one-dimensional persistent homology over the focal paper's semantic neighborhood to measure the persistence of topological gaps in the surrounding semantic geometry. Larger values indicate more persistent local loop or gap structure.

\paragraph{Mean betweenness}
Let $b_j$ denote the citation-network betweenness centrality of prior semantic neighbor $j$. We define
\begin{equation}
B_i = \frac{1}{K}\sum_{j \in \mathcal{N}_K(i)} b_j,
\end{equation}
so that larger $B_i$ indicates that the focal paper is surrounded by prior work occupying stronger bridging positions in the citation network.

\begin{figure}[t]
    \centering
    \includegraphics[width=0.95\columnwidth]
    {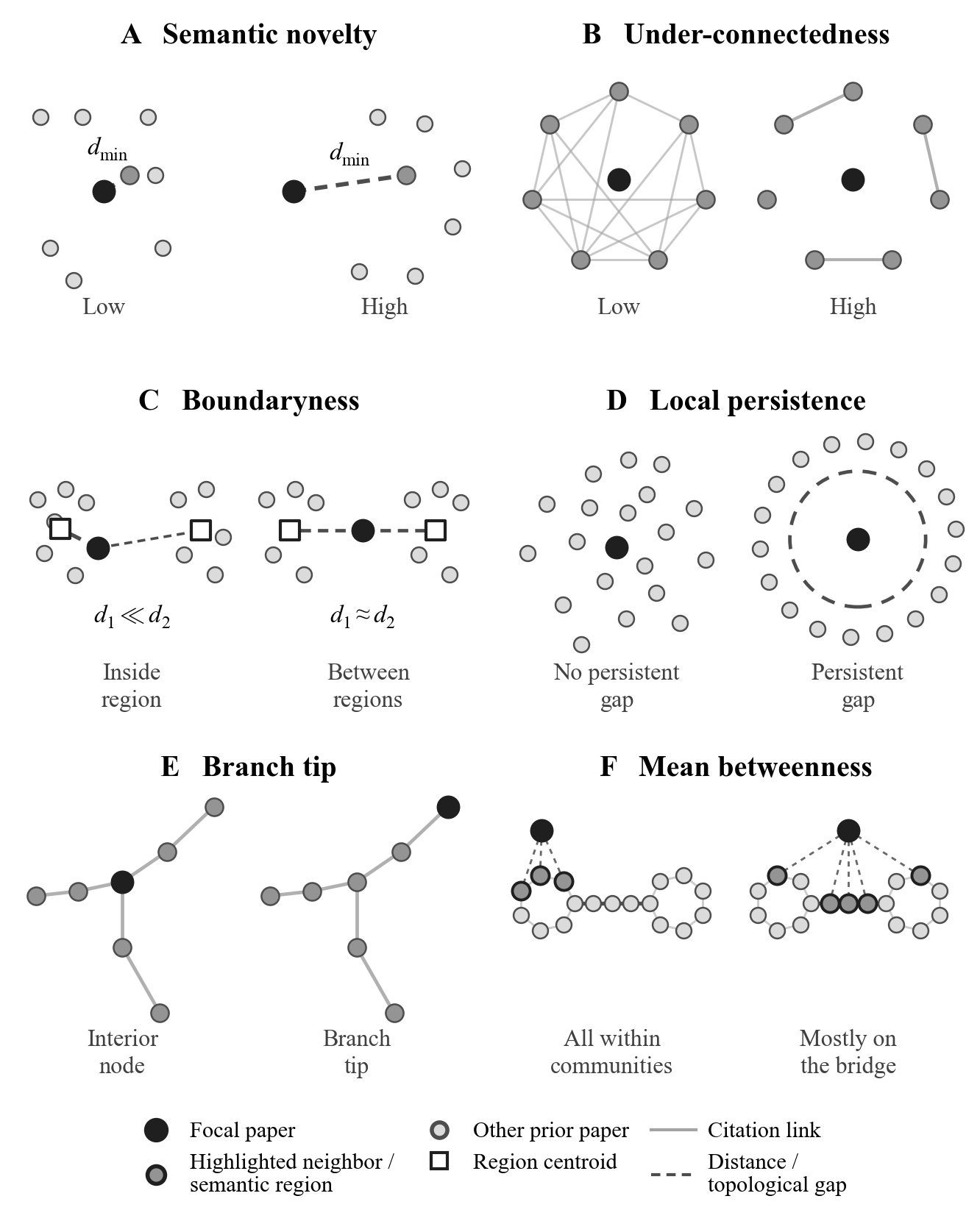}
    \vspace{-1ex}
    \caption{Six measures of local scientific context.
    (A) Semantic novelty; (B) under-connectedness;
    (C) boundaryness; (D) local persistence;
    (E) branch-tip position; and (F) mean betweenness.}
    \label{fig:search_features}
    \vskip -1ex
\end{figure}

These measures (visualized in Fig.~\ref{fig:search_features}) distinguish semantic distance from prior work, connectivity among nearby prior work, position relative to semantic regions, local topological structure, location along the semantic backbone, and the citation-network position of neighboring papers. We use them jointly in Section~\ref{sec:impact-context} to examine whether different forms of scientific context are associated with subsequent recognition and disruption.

\subsection{Scientific Consequences: Recognition and Disruption}

Positioning work in a less-developed or less-connected part of the landscape does not by itself imply scientific value. We therefore distinguish two conceptually different consequences of scientific search: \emph{recognition}, capturing subsequent scientific attention, and \emph{disruptive influence}, capturing how later work reorganizes its relationship to a focal contribution and its predecessors.

For recognition, our primary measure is SciSciNet's level-1 normalized citation impact, which adjusts citations relative to contemporaneous work in the same scientific field. Subsequent analyses additionally use fixed-window citation counts and indicators for highly cited work. These measures capture the extent to which a paper attracts subsequent scientific attention.

For disruption, we use the CD index. Let $N_i$ denote later papers that cite the focal paper but not its predecessors, $N_j$ later papers that cite both the focal paper and its predecessors, and $N_k$ later papers that cite the predecessors without citing the focal paper. The disruption score is \begin{equation} D = \frac{N_i-N_j}{N_i+N_j+N_k}, \end{equation} with values ranging from $-1$ to $1$. Positive values indicate that subsequent research increasingly builds on the focal contribution while bypassing its predecessors, whereas negative values indicate that it more often develops or consolidates an existing line of work.

Recognition and disruption therefore capture different forms of scientific consequence. A paper may attract substantial attention while reinforcing an established trajectory, or receive more limited recognition while nevertheless changing how later work relates to prior knowledge. We do not treat either measure as a universal definition of scientific value; instead, their distinction allows us to ask whether different forms of scientific search are associated with different subsequent outcomes.

Together, these measurements allow us to study scientific search at several scales. We first ask how the community as a whole redistributes activity across the semantic landscape over time. We then examine how semantic and topological positions relate to subsequent recognition and disruption, before turning to heterogeneity in how individual researchers navigate this evolving landscape.

\section{Scientific Search and Landscape Evolution}

\label{sec:regions}

\begin{figure}[t]
    \centering
    \vspace{2ex}
    \includegraphics[width=\columnwidth]{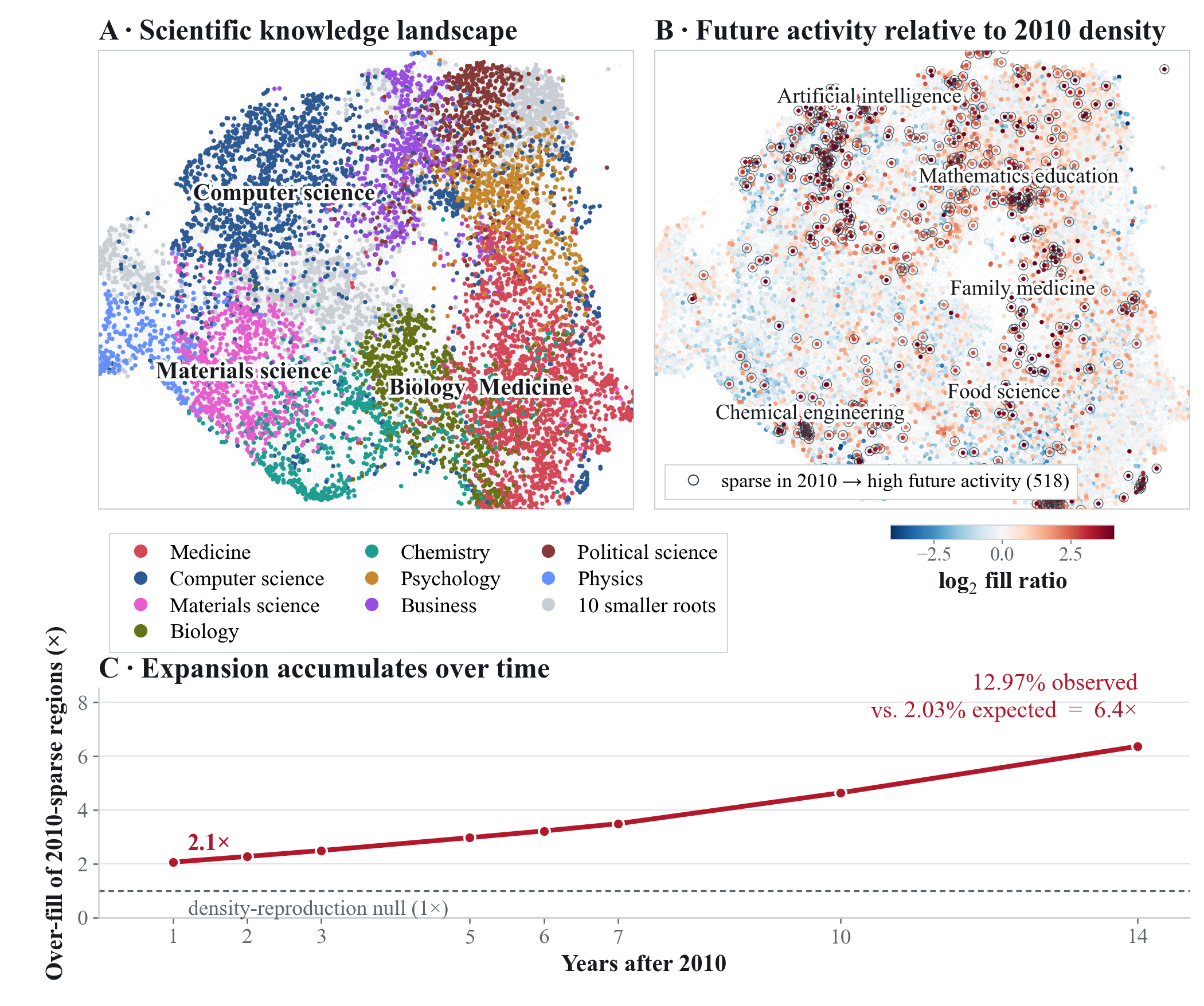}
    \vspace{-3.5ex}
    \caption{
    Science progressively expands into previously underdeveloped regions.
    \textbf{(A)} Semantic regions colored by dominant field.
    \textbf{(B)} Post-2010 activity relative to the density expected from the pre-2011 landscape;
    circles mark the 518 regions that were in the bottom density decile in 2010
    and the top quartile of activity during 2011--2024.
    \textbf{(C)} The over-fill of 2010-sparse regions increases from
    2.1$\times$ after one year to 6.4$\times$ over 2011--2024.
    }
    \label{fig:regions}
    \vskip -.5ex
\end{figure}

\noindent\textbf{RQ1: How Does Science Expand Across the Knowledge Landscape?}
Scientific activity could largely reproduce the landscape it inherits, with already-developed regions continuing to attract most future work. Alternatively, collective scientific search may progressively expand into regions that previously received little attention. We therefore ask how future scientific activity is allocated relative to the prior distribution of knowledge.

\subsection{Design: A Backward-looking Regional Census}

To examine this at the collective level, we partition the 
full 1990--2024 corpus of 82.9M papers into 10,000 regions 
using k-means in the 50-dimensional semantic space. Taking 
a census at $T=2010$, we measure regional density by the 
number of papers published through 2010 and subsequent 
activity during 2011--2024. We define the bottom density 
decile at $T$ as previously underdeveloped regions and 
compare their subsequent activity with a null reproducing 
the pre-2011 distribution of scientific attention. The 
UMAP in Fig.~\ref{fig:regions} is used only for visualization.

At the aggregate level, future scientific activity does not simply reproduce the distribution
present in 2010. Regions in the bottom density decile contained only 2.03\% of the pre-2011
literature, yet received 12.97\% of papers published during 2011--2024---a 6.4$\times$ over-fill
relative to the density-reproduction null (Fig.~\ref{fig:regions}B--C).
The result is not specific to the decile cutoff: across sparse-region thresholds from 5\% to 25\%,
these regions receive 3--13$\times$ their density-predicted share.
Regional activity before and after the census is also substantially less aligned than expected:
$\rho=-0.22$, compared with $\rho\approx0.996$ under a label-permutation null that holds each
region's total activity fixed while randomly reassigning papers between the pre- and post-2010
periods.

\subsection{Expansion into Sparse Regions Accumulates Over Time}

The endpoint alone does not reveal whether this redistribution is immediate or accumulates
gradually. We therefore repeat the comparison over increasingly long post-2010 horizons while
holding the regional partition and the set of 2010-sparse regions fixed.

The resulting pattern is monotonic (Fig.~\ref{fig:regions}C). Previously sparse regions receive
2.1$\times$ their expected share after one year, increasing to 3.0$\times$ after five years,
4.6$\times$ after ten years, and 6.4$\times$ after fourteen years. 
Future science therefore initially resembles the landscape it inherits,
but its allocation becomes progressively less tied to where knowledge was already concentrated.

This does not imply that every discipline expands in the same way: the aggregate pattern is
substantially heterogeneous across fields. Rather, at the level of science as a whole, established
regions coexist with a systematic expansion of activity into previously less-developed territory.
Expansion, however, does not tell us whether research in those regions is more recognized or more
consequential. We turn to this distinction next.

\section{Scientific Search and Scientific Consequence}
\label{sec:impact}

\noindent\textbf{RQ2. How Does Scientific Search Relate to Recognition and Disruptive Influence?} Section~\ref{sec:regions} showed that scientific activity does not simply reproduce the landscape it inherits: over time, substantial effort moves into regions that were previously less developed. Expansion alone, however, does not tell us what happens to work entering those regions. We therefore turn from the \emph{allocation} of scientific effort to its consequences: does exploratory work receive greater recognition, exert greater disruptive influence on subsequent research, or neither?

Recognition and disruption capture distinct dimensions of scientific consequence and need not coincide. Empirically, ten-year citations and the disruption index are nearly orthogonal in our estimation sample ($\rho=-0.04$). We examine their relationship with scientific search through two complementary views introduced in Section~\ref{sec:preliminaries}: first, a paper's semantic position relative to prior work, and second, the structure of the prior scientific context surrounding that position.

\subsection{Semantic Position and Scientific Consequence} \label{sec:impact-semantic} 
We first ask what happens to papers that enter semantically less-developed territory. We measure semantic exploration using the backward-looking sparsity defined in Section~\ref{sec:preliminaries}: the mean cosine distance from a focal paper to its ten nearest strictly earlier predecessors. Because only prior work enters the neighborhood, sparsity describes how developed the surrounding semantic territory was when the paper appeared.

\noindent\textbf{Citation recognition.} Researchers who systematically work in sparse regions may differ from those working in established ones, so a cross-sectional association between sparsity and citations could partly reflect researcher selection. We therefore compare estimates across researchers with estimates that additionally absorb author fixed effects, asking whether a researcher's relatively sparser papers receive different recognition from that same researcher's denser papers.
 
Semantic sparsity is consistently associated with lower citation recognition (Table~\ref{tab:semantic-consequence}). For field-normalized citations, a $+1$~SD increase in sparsity is associated with a coefficient of $-0.03$ across authors and $-0.05$ within authors. The same negative pattern appears in the probability of reaching the top 10\% of the citation distribution and across all six citation outcomes reported in Appendix~Table~\ref{tab:impact-full}. The stronger within-author estimate indicates that the recognition penalty is not explained only by persistent differences between researchers, i.e., within the same researcher, work entering less-developed semantic territory tends to receive less conventional recognition.

\begin{table}[t] 
\centering 
\small 
\setlength{\tabcolsep}{5pt} 
\renewcommand{\arraystretch}{0.95} 
\caption{Semantic position and scientific consequence. Coefficients correspond to a $+1$ SD increase in semantic sparsity.} \label{tab:semantic-consequence} 
\begin{tabular}{lcc} 
\toprule Outcome & Across authors & Within author \\ 
\midrule 
\multicolumn{3}{l}{\textit{Citation recognition}} \\ 
Field-normalized citations & $-0.0330$ & $\mathbf{-0.0540}$ \\
& $(0.00025)$ & $(0.00017)$ \\ 
Top-10\% citation probability & $-0.0138$ & $\mathbf{-0.0210}$ \\
& $(0.00008)$ & $(0.00007)$ \\
\midrule 
\multicolumn{3}{l}{\textit{Recognition vs.\ disruption on the same papers}} \\
Ten-year citation recognition & 
\multicolumn{2}{c}{$\mathbf{-0.0853}$ $(0.0053)$} \\
Disruption (CD) & \multicolumn{2}{c}{$\mathbf{+0.0095}$ $(0.0017)$} \\
\bottomrule 
\vspace{0.1pt}
\vspace{-1.5ex}
\end{tabular} 
\vspace{0.1pt} 
{\footnotesize Field-normalized citations use level-1 scientific fields; the final two rows use standardized outcomes estimated on the same papers and specification.} 
\vspace{-1ex}
\end{table}

\noindent\textbf{Disruptive influence.} Citation recognition is only one consequence of scientific work. We next ask whether semantic sparsity is associated with disruption---whether subsequent research builds on a focal contribution while moving away from its predecessors. Because the CD index is poorly resolved for papers with limited forward citation history, our primary disruption analysis considers papers with at least ten forward citations and absorbs level-1 concept$\times$year fixed effects.

\begin{figure}[t] 
\centering 
\includegraphics[width=\columnwidth]{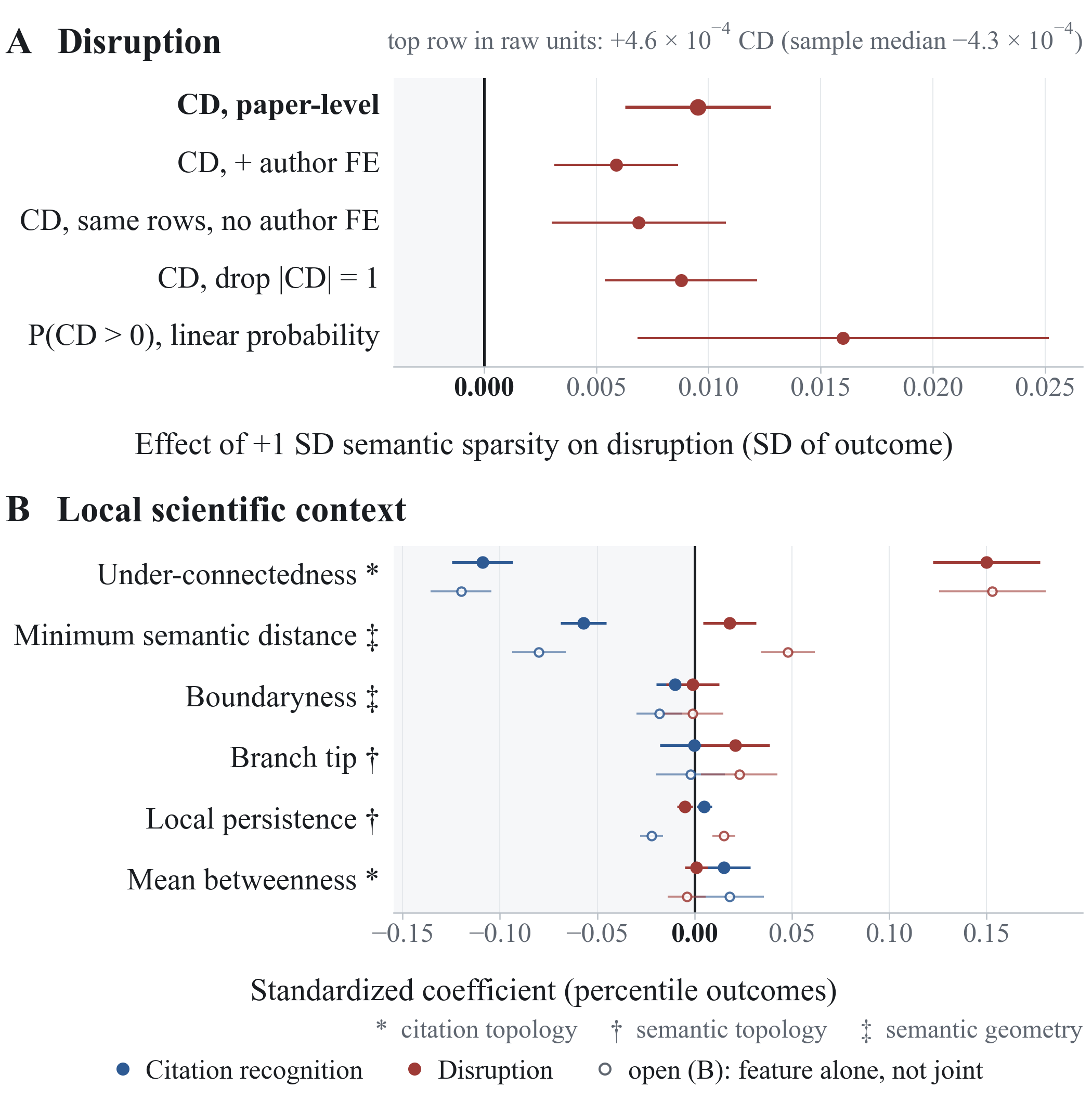} 
\vspace{-3.25ex}
\caption{Semantic exploration and scientific consequence. 
\textbf{(A)} Semantic sparsity is associated with a small positive shift in disruption across alternative specifications. \textbf{(B)} Among six measures of local context, under-connectedness shows the strongest divergence between lower citation recognition and greater disruption. Filled markers in (B) show joint specifications and open markers show single-feature estimates; error bars are 95\% confidence intervals. } 
\label{fig:impact} 
\vskip -1.5ex
\end{figure}

Semantic sparsity is associated with a positive but substantially smaller shift in disruption. At the paper level, a $+1$~SD increase in sparsity corresponds to a $+0.0095$~SD increase in CD (Fig.~\ref{fig:impact}A). The direction persists after adding author fixed effects, on the same author-eligible rows without author effects, after excluding boundary values $|CD|=1$, and when disruption is represented by whether $CD>0$. In raw CD units, however, the primary estimate is only $4.6\times10^{-4}$, indicating that the magnitude of this relationship is modest.

To compare the two consequences directly, we estimate ten-year citation recognition on the same papers and under the same specification. The contrast is pronounced: a $+1$~SD increase in semantic sparsity is associated with $-0.0853$~SD in citation recognition but only $+0.0095$~SD in disruption (Table~\ref{tab:semantic-consequence}). Semantic exploration therefore does not produce a symmetric recognition--disruption tradeoff. The robust result is a substantial recognition penalty; disruption does not follow the same negative gradient and instead shifts only modestly in the positive direction. Under the broader citation-history inclusion criterion, this positive disruption association is not detected; we report this qualification and the full robustness analysis in Appendix Fig~\ref{fig:disruption-robustness}.

This asymmetry also motivates a deeper question. Semantic position strongly orders recognition but only weakly distinguishes disruptive influence. Distance from prior work alone may therefore be insufficient to characterize the forms of scientific exploration that most reorganize subsequent research. We next ask not only \emph{where} a paper lies in the semantic landscape, but how the prior knowledge surrounding that position is organized.

\subsection{Exploration Through Scientific Context}
\label{sec:impact-context}
Semantic position captures one form of exploration, but the structure of the surrounding prior knowledge may provide additional information about a paper's subsequent scientific consequence. We therefore ask whether the six local semantic and citation features introduced in Section~\ref{sec:local-context} are associated with recognition and disruption, and whether these associations persist after accounting for alternative descriptions of local scientific context.

\noindent\textbf{Experimental design.}
We evaluate the six local-context measures using 742,100 focal papers published in 2010. For each focal paper, the semantic neighborhood contains only papers published strictly before 2010, preventing future information from entering the exploration measures. For this analysis, recognition is measured by within-field five-year citation percentile and disruption by disruption percentile within publication year. For each feature, we estimate both a single-feature specification and a joint specification containing all six measures. All specifications include primary-field fixed effects. The joint model tests whether each association persists after accounting for alternative aspects of semantic geometry, semantic topology, and citation topology.

\noindent\textbf{Under-connectedness shows the strongest recognition--disruption divergence.}
Across the six measures, under-connectedness exhibits the clearest combination of lower recognition and greater disruption (Fig.~\ref{fig:impact}B; Table~\ref{tab:joint-features}). In the joint specification, a one-standard-deviation increase in under-connectedness is associated with a $-0.109$ standardized change in five-year citation recognition and a $+0.150$ standardized change in disruption, the largest coefficient magnitudes for either outcome among the six measures.

\begin{table}[t]
\centering\small
\caption{Local semantic and topological features, 2010. Each cell is the
coefficient from the model containing all six features.
The outcomes are the within-field five-year citation percentile and
disruption percentile. All specifications include primary-field fixed
effects. Standard errors in parentheses.
\textsuperscript{*}Citation topology;
\textsuperscript{\(\dagger\)}semantic topology;
\textsuperscript{\(\ddagger\)}semantic geometry.
The shaded row highlights the feature with the largest association with both outcomes.}
\label{tab:joint-features}
\begin{tabular}{lcc}
\toprule
Feature & Citations & Disruption \\
\midrule

\rowcolor{underconnGray}
Under-connectedness\textsuperscript{*}
    & $-0.109$ & $+0.150$ \\
\rowcolor{underconnGray}
    & (0.008) & (0.014) \\

Minimum semantic distance\textsuperscript{\(\ddagger\)}
    & $-0.057$ & $+0.018$ \\
    & (0.006) & (0.007) \\

Boundaryness\textsuperscript{\(\ddagger\)}
    & $-0.010$ & $-0.001$ \\
    & (0.005) & (0.007) \\

Branch tip\textsuperscript{\(\dagger\)}
    & $-0.0003$ & $+0.021$ \\
    & (0.009) & (0.009) \\

Local persistence\textsuperscript{\(\dagger\)}
    & $+0.005$ & $-0.005$ \\
    & (0.002) & (0.002) \\

Mean betweenness\textsuperscript{*}
    & $+0.015$ & $+0.001$ \\
    & (0.007) & (0.003) \\

\bottomrule
\end{tabular}
\end{table}

This pattern is not explained by semantic novelty alone. Semantic novelty, measured as minimum semantic distance, is also associated with lower recognition, but its joint coefficient is smaller ($-0.057$), and its positive association with disruption is much weaker ($+0.018$). Boundaryness is nearly unrelated to disruption after joint adjustment ($-0.001$), branch-tip position shows only a modest positive association ($+0.021$), and local persistence and mean betweenness are close to zero.

Under-connectedness also remains comparatively stable after adjustment for the other measures. Its recognition coefficient changes from $-0.120$ in the single-feature model to $-0.109$ in the joint model, while its disruption coefficient changes from $+0.153$ to $+0.150$ (Appendix Table~\ref{tab:alone-joint-regressions}). By comparison, the disruption coefficient for semantic novelty declines from $+0.048$ to $+0.018$, while local persistence changes from $+0.015$ to $-0.005$.

Together, these results indicate that the organization of nearby prior knowledge captures a dimension of scientific exploration not reducible to semantic distance alone. Papers whose closest semantic predecessors are weakly connected in the citation network are associated with lower subsequent recognition and greater disruption. Among the six measures considered here, the strongest recognition--disruption divergence therefore occurs not simply when a paper lies far from prior work, but when it emerges from a semantic neighborhood whose relevant predecessors remain disconnected.
The same pattern emerges nonparametrically across the joint distribution, with disruption increasing with under-connectedness within semantic-novelty and boundaryness strata.

More broadly, these findings reinforce the distinction between recognition and disruptive influence: scientific contexts associated with greater conventional attention are not necessarily those associated with greater reorganization of subsequent research. This motivates the next question of whether these aggregate patterns reflect a common mode of scientific search or heterogeneous researcher trajectories through the knowledge landscape.

\section{Heterogeneous Scientific Search}
\label{sec:career}

\noindent\textbf{RQ3. How Does Collective Scientific Search Emerge from Heterogeneous Researchers?}
The preceding analyses characterize where scientific activity expands and how different positions in the knowledge landscape are associated with scientific consequence. Yet these aggregate patterns need not describe the behavior of any representative researcher. Collective scientific search may instead emerge from researchers who occupy different parts of the landscape and whose search behavior changes differently over their careers. We therefore ask how researchers navigate the semantic landscape and whether these heterogeneous trajectories are associated with different stages of the regional expansion documented in Section~\ref{sec:regions}.

\subsection{Scientific careers follow heterogeneous search trajectories}
\label{sec:cluster}

For each researcher, we track the mean crowdedness of the regions in which they publish over career ages $0$--$10$. Crowdedness is derived from the backward-looking semantic sparsity measure in Section~\ref{sec:preliminaries}, excluding the focal researcher's own prior work from the nearest-neighbor set and benchmarking each paper within its level-1 concept and publication year. Requiring at least a ten-year publication span, at least ten papers, and activity in at least six career-age cells yields 1,939,599 researchers entering between 1995 and 2014.

\begin{figure}[t]
    \centering
    \includegraphics[width=\columnwidth]{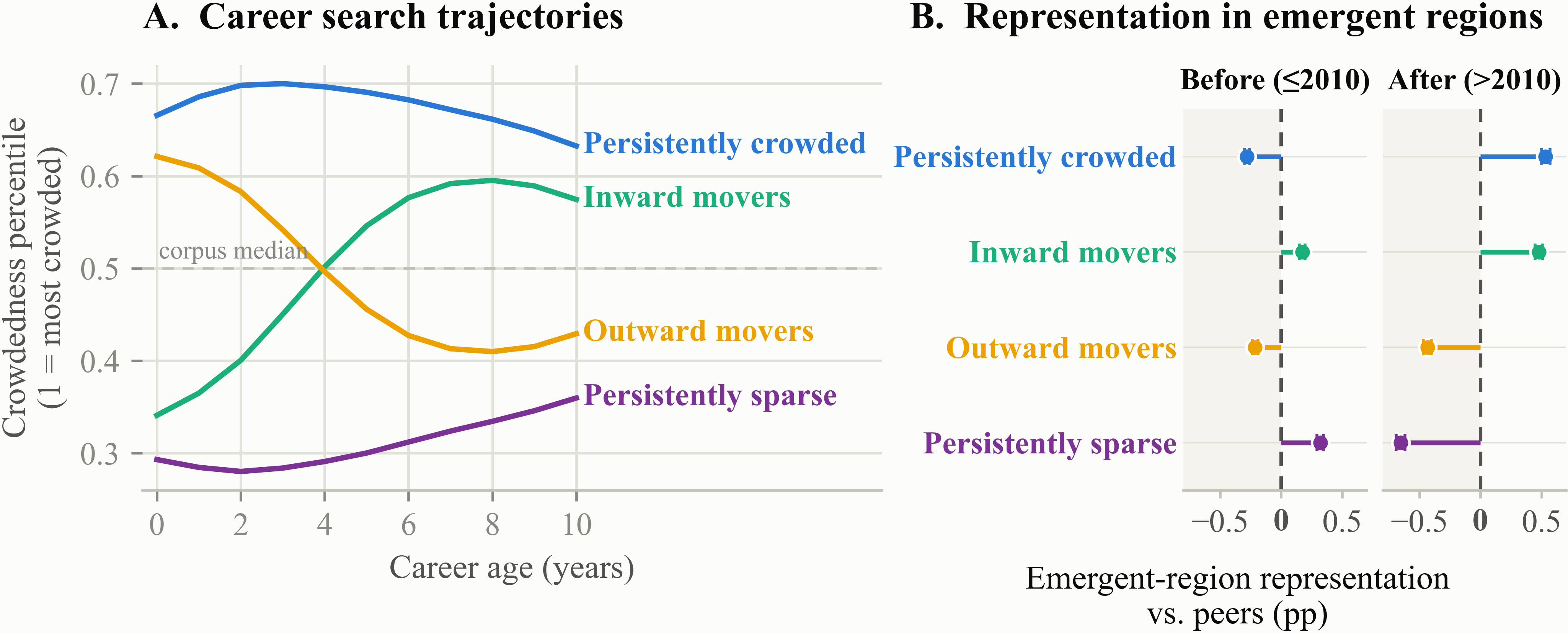}
    \caption{
    Heterogeneous career search trajectories are associated with different stages of regional expansion.
    \textbf{(A)} Mean crowdedness of the regions in which researchers publish over
    career ages 0--10 for four descriptive trajectory strata
    ($n=1{,}939{,}599$); higher values indicate more crowded semantic territory.
    \textbf{(B)} Representation in the 518 regions identified in
    Section~\ref{sec:regions} as emergent, before and after the $T=2010$ census.
    Values are percentage-point differences in emergent-region representation
    relative to same-entry-year peers; horizontal whiskers indicate 95\%
    bootstrap confidence intervals.
    }
    \label{fig:careers}
\end{figure}

Researchers differ both in \emph{where} they tend to publish and in \emph{how} that
position changes over their careers (Fig.~\ref{fig:careers}A). One stratum remains
persistently in relatively crowded territory, while another remains predominantly
sparse. Between these extremes, inward movers shift from relatively sparse toward
denser regions, from a mean crowdedness of approximately $0.34$ to $0.58$, whereas
outward movers shift in the opposite direction, from approximately $0.62$ to $0.43$.
Thus, the aggregate scientific landscape is not generated by a single representative
career trajectory.

These four strata should be interpreted as descriptive summaries rather than
discrete researcher types. Career trajectories form a largely continuous
distribution, and the four-way partition is used to summarize variation in both
overall position and direction of movement. The analysis is also
survivor-conditional: it characterizes researchers who sustain decade-long
publication careers rather than the full population of researchers.

\subsection{Heterogeneous Trajectories Occupy Different Stages of Collective Expansion}
\label{sec:traj_expansion}

Heterogeneity matters for collective scientific search if different career
trajectories are associated with different stages of regional expansion. We
therefore join the career panel to the same 10,000-region partition from
Section~\ref{sec:regions} and examine the 518 regions identified as emergent.
Splitting at the same $T=2010$ census distinguishes researchers already present
before these regions expanded from those entering as expansion was underway.
Figure~\ref{fig:careers}B reports contrasts relative to same-entry-year peers.

Before 2010, persistently sparse researchers are the most disproportionately
represented in regions that later emerge: 1.97\% of their papers fall in these
regions, compared with 1.35\% for persistently crowded researchers
(1.46$\times$). Notably, outward movers are not over-represented,
suggesting that pre-emergence participation is associated with sustained
occupation of sparse territory rather than simply movement toward sparsity.

After 2010, the ordering reverses: persistently crowded researchers become the
most represented in these regions (6.61\%), while persistently sparse
researchers fall to 5.31\%. Thus, collective expansion is associated with a
changing researcher composition---persistently sparse trajectories are more
prominent before regional emergence, whereas more crowded-search trajectories
become more prominent once expansion is underway. We interpret this as a
descriptive researcher signature across stages of regional development, not as
evidence that any trajectory causes a region to emerge.

\subsection{Recognition Varies with Trajectory, Not Just Position}
\label{sec:traj_rec}

The trajectory strata also differ in conventional scientific recognition. For each
stratum, we compare papers' five-year citation percentiles with those of researchers
from the same entry cohort and at the same career age. Citation percentiles are
computed within level-1 concept $\times$ publication year, and the primary analysis
contains $1{,}298{,}347$ fully observed researchers entering between 1995 and 2009.

\begin{table}[t]
\centering
\small
\setlength{\tabcolsep}{3pt}
\renewcommand{\arraystretch}{0.92}
\vspace{-0.5ex}
\caption{Career trajectories and recognition. Five-year citation-percentile gaps (percentage points) relative to same-cohort, same-age peers, field-year normalized.}
\label{tab:career-contrast}

\begin{tabular}{@{}lrrrrr@{}}
\toprule
Stratum & 0--1 & 2--3 & 4--5 & 6--7 & 8--10 \\
\midrule
Persistently crowded
 & $+0.63$ & $+0.53$ & $+0.39$ & $+0.28$ & $+0.35$ \\
Inward movers
 & $-2.38$ & $-1.78$ & $-1.14$ & $-0.76$ & $-0.52$ \\
Outward movers
 & $+2.10$ & $+1.53$ & $+1.07$ & $+0.89$ & $+0.71$ \\
Persistently sparse
 & $-0.28$ & $-0.26$ & $-0.27$ & $-0.37$ & $-0.49$ \\
\bottomrule
\end{tabular}
\vspace{-1.5ex}
\end{table}

Recognition is associated with longitudinal trajectory rather than simply average
semantic position (Table~\ref{tab:career-contrast}). Outward movers remain above
their same-cohort, same-age peers throughout the observed career, with an advantage
declining from $+2.10$ to $+0.71$ percentage points, whereas inward movers remain
below their peers, from $-2.38$ to $-0.52$ points. Yet the two groups occupy nearly
identical average crowdedness over their careers ($0.491$ and $0.503$,
respectively). Persistently crowded and persistently sparse researchers, by contrast,
differ much more strongly in where they publish than in their citation standing.

These differences are precise but modest and should not be interpreted as causal
returns to a particular search strategy. The strata may also differ in collaboration,
productivity, venue choice, and other characteristics. Rather, this shows that
the scientific consequences associated with a researcher's search behavior cannot be
reduced to average semantic position alone.

\subsection{Implications for Open-Ended AI Scientists}
\label{sec:traj_implication}

The career analysis reveals a feature of human scientific search that is invisible
when papers or proposals are evaluated independently: the population is heterogeneous
not only in \emph{where} researchers work, but also in \emph{how their search changes
over time}. Some researchers remain in crowded or sparse territory, while others move
substantially between them; these trajectories are associated with different stages
of regional expansion and different patterns of recognition. These findings motivate extending advances in LLM personalization~\cite{zhang2025personalization,ni2026reasoning,ni2026sparse} toward personalized AI co-scientists~\cite{ni2026personalized} that accommodate heterogeneous scientific search behaviors.

For autonomous science, this shifts attention from the quality of an individual agent
to the search distribution generated by a population of agents. Existing evidence
that AI-generated research ideas can be substantially more concentrated than
comparable human ideas~\cite{tang2026narrow} suggests that repeated agents sharing
models, context-selection procedures, and objectives may repeatedly search similar
regions. This is particularly relevant for priorliterature-grounded systems~\cite{wang2024scimon,
yang2025moosechem}, where retrieved prior work helps define the context from which
new hypotheses are generated. An agent can therefore produce individually plausible
ideas while a population of similar agents collectively explores only a narrow
portion of the scientific landscape.

The relevant design question is consequently not only \emph{what should one AI
scientist optimize?}, but \emph{what scientific search process emerges when many such
agents operate repeatedly?} Our results further show that conventional recognition,
disruptive influence, and participation in regional expansion need not favor the same
parts of the search landscape. Evaluation of open-ended AI science should therefore
consider not only individual outputs, but whether repeated agents concentrate in the
same regions, select similar scientific contexts, or preserve heterogeneous search behavior over time.
Our framework can be applied to AI-generated research papers or ideas to characterize their semantic positions and scientific contexts over time. Future experiments with populations of AI scientists could examine how different search objectives and context-selection strategies shape collective exploration relative to the human baseline.
Human heterogeneity is not an optimal policy to imitate; it provides an empirical reference showing that imposing the same objective and context-selection mechanism on every autonomous scientist is itself a consequential design choice rather than a neutral default.

\section{Conclusion}

We studied human science as search over an evolving knowledge landscape, asking where scientific effort moves, how different positions and contexts relate to subsequent consequences, and how researchers differ in navigating this landscape over their careers. Across these analyses, we find that science does not simply reproduce its existing concentration: activity expands into previously underdeveloped regions, recognition and disruptive influence need not favor the same scientific contexts, and aggregate expansion emerges from heterogeneous researcher trajectories.

These findings provide an empirical reference for increasingly open-ended AI scientists. As autonomous systems gain greater influence over what to investigate and what knowledge to draw upon, their behavior should be evaluated not only by the quality of individual outputs, but by the search distribution they collectively produce. The framework developed here offers a way to study whether future human--AI and autonomous scientific ecosystems reproduce, narrow, or reshape the scientific landscape.

\section*{Acknowledgment}
This research is supported by the National Science Foundation under grant number IIS2239881 and the Google Cloud Research Credits program.
The authors used ChatGPT (OpenAI) to assist with language
editing and research code development and debugging.

\appendix
\noindent \textbf{Additional Evidence for Scientific Consequence}

\begin{figure}[t]
    \centering
    \vspace{-1ex}
    \includegraphics[width=0.75\columnwidth]{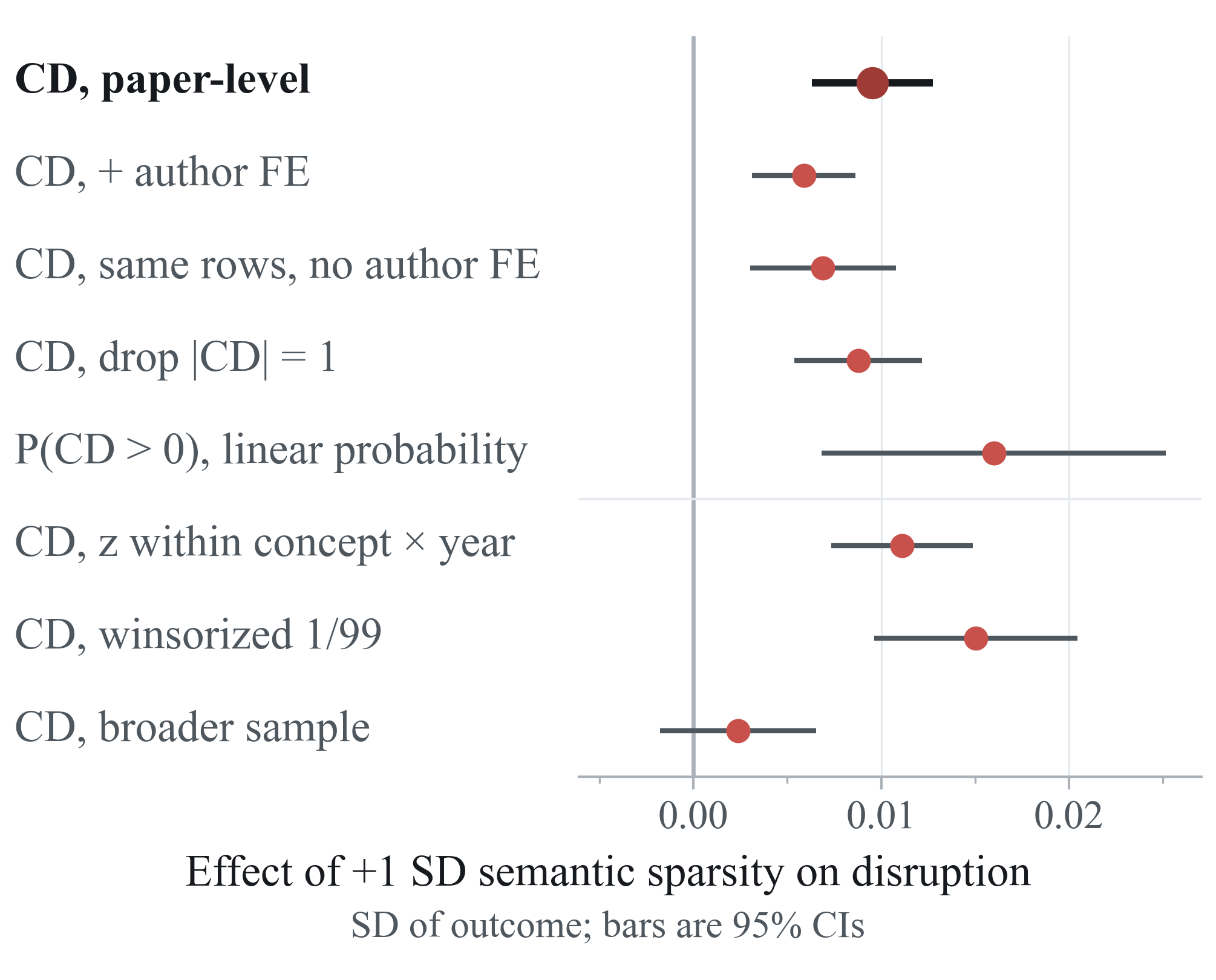}
    \vspace{-2ex}
    \caption{Robustness of the semantic sparsity--disruption association.
    Points show estimated effects of a one-standard-deviation increase in semantic sparsity on disruption; bars indicate 95\% confidence intervals. 
    }
    \label{fig:disruption-robustness}
    \vspace{-1ex}
\end{figure}

Section~\ref{sec:impact} reports the main associations between semantic position
and scientific consequence. Here we provide additional evidence for
the two central patterns. Figure~\ref{fig:disruption-robustness}
examines whether the modest positive association between semantic
sparsity and disruption persists across alternative specifications
and sample restrictions. Table~\ref{tab:impact-full} complements the
main citation results with additional normalized, fixed-window, and
upper-tail recognition outcomes, reported both across and within
researchers.

\begin{table}[t]
\centering
\footnotesize
\setlength{\tabcolsep}{3pt}
\renewcommand{\arraystretch}{0.90}

\caption{Semantic sparsity and citation recognition.
Effects per $+1$ SD sparsity (SEs in parentheses).
Continuous outcomes use asinh units; top-citation
outcomes are linear-probability effects.}
\label{tab:impact-full}

\begin{tabular}{@{}lcc@{}}
\toprule
Outcome & Across authors & Within author \\
\midrule
Field-normalized citations
 & $-0.0330$ & $\mathbf{-0.0540}$ \\
 & $(0.00025)$ & $(0.00017)$ \\

Broad-field normalized citations
 & $-0.0360$ & $\mathbf{-0.0586}$ \\
 & $(0.00028)$ & $(0.00018)$ \\

Ten-year citations
 & $-0.0213$ & $\mathbf{-0.0809}$ \\
 & $(0.00061)$ & $(0.00029)$ \\
\midrule
Top-10\% citation probability
 & $-0.0138$ & $\mathbf{-0.0210}$ \\
 & $(0.00008)$ & $(0.00007)$ \\

Top-5\% citation probability
 & $-0.0148$ & $\mathbf{-0.0184}$ \\
 & $(0.00009)$ & $(0.00007)$ \\

Top-1\% citation probability
 & $-0.0075$ & $\mathbf{-0.0069}$ \\
 & $(0.00005)$ & $(0.00004)$ \\
\bottomrule
\vspace{0.1pt}
\vspace{-1.5ex}
\end{tabular}
\vspace{.1pt}
{\scriptsize
Field-normalized citations use level-1 concepts;
broad-field normalization uses level-0.
All estimates use 2010--2020 author--paper observations.
\par}
\end{table}

\noindent \textbf{Career Trajectory Diagnostics}
\label{app:career-diagnostics}

\begin{figure}[t]
    \centering
    \includegraphics[width=0.85\columnwidth]
    {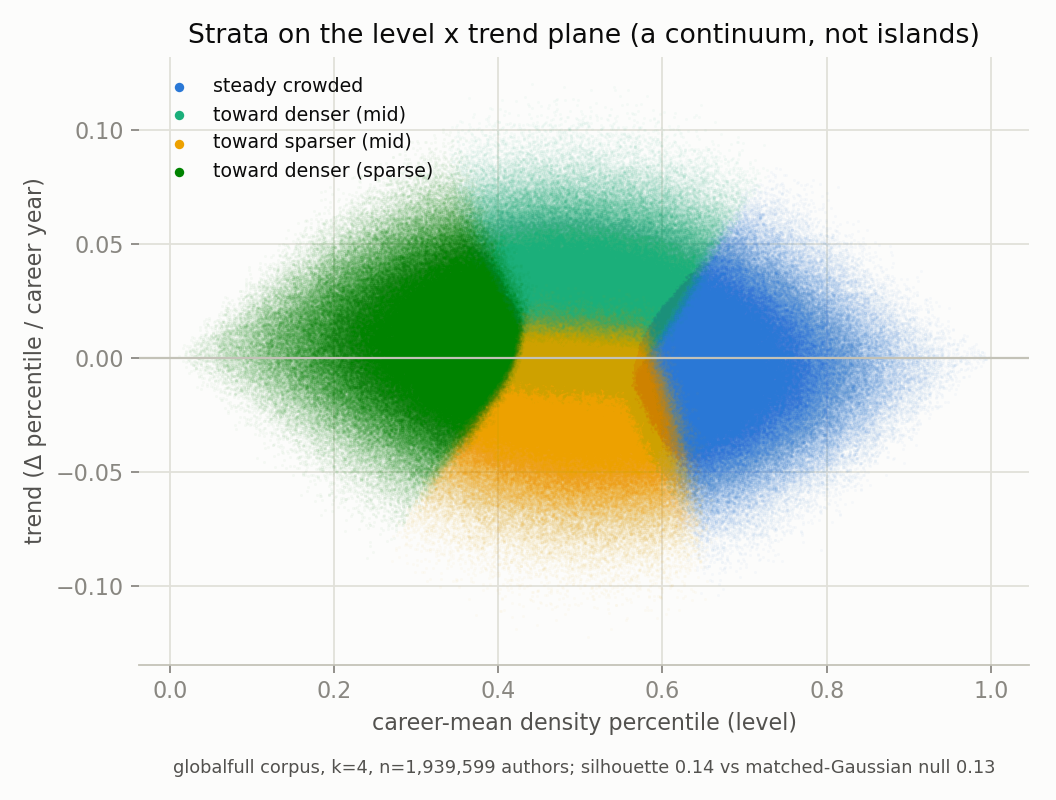}
    \vspace{-1ex}
    \caption{Career trajectory strata summarize a continuous distribution.
    Researchers are positioned by their mean crowdedness over career ages and their linear trend over the same period; colors indicate the
    four strata in Section~\ref{sec:career}.
    }
    \label{fig:career-continuum}
    \vspace{-1ex}
\end{figure}

The four career trajectories in Section~\ref{sec:career} are used as a descriptive stratification, not as evidence for four discrete researcher types. Figure~\ref{fig:career-continuum} makes this distinction explicit by showing researchers jointly by their average crowdedness and career trend.

\noindent \textbf{Data and Corpus Construction}
\label{app:data}

\paragraph{SciSciNet-v2}
We use SciSciNet-v2~\cite{lin2023sciscinet}, reconstructed from OpenAlex, which provides publication metadata, fields, authors, citation links, and impact measures for approximately 250 million papers. Its 768-dimensional document embeddings cover roughly 111 million papers. Deduplicating the released embedding shards yields 110,867,496 distinct embedded papers.

\paragraph{Corpus construction}
The analytic corpus retains research-oriented articles, proceedings articles, preprints, posted content, and book chapters published in 1990--2024, excluding retractions and requiring level-1 field information. This yields 82,901,772 papers. Field coverage is not a citation threshold: zero-citation papers remain included. SciSciNet-v2 assigns papers to 19 broad (level-0) disciplines and 284 more specific (level-1) concepts. We use level-1, assigning a paper its highest-scoring OpenAlex concept as its primary field.

\paragraph{Variables and linked records}
Using OpenAlex paper identifiers, we link document embeddings and publication years with field and author assignments, directed citation links, normalized and fixed-window citation measures, and disruption scores. Our primary recognition outcome is SciSciNet's level-1 normalized citation impact.

\paragraph{Analysis-specific samples}
The region-level analysis uses the full 1990--2024 universe: 30,243,890 papers through 2010 and 52,657,882 during 2011--2024. Consequence analyses focus on 2010--2020 (38,663,145 papers before outcome-specific restrictions) to allow citation and disruption measures to mature. Additional citation-history and reference-coverage restrictions are stated with the relevant analyses.

\begin{table}[t]
\centering
\footnotesize
\setlength{\tabcolsep}{3pt}
\renewcommand{\arraystretch}{0.95}
\caption{Local-context associations (2010).
Standardized coefficients for single-feature (A) and
joint (J) models; standard errors in
parentheses. Primary-field fixed effects; $n=742{,}100$.}
\label{tab:alone-joint-regressions}

\begin{tabular}{@{}lcc@{}}
\toprule
Feature & Citations (A / J) & Disruption (A / J) \\
\midrule
\textbf{Under-connectedness}
& $-0.120 / -0.109$ & $+0.153 / +0.150$ \\
& $(.008 / .008)$ & $(.014 / .014)$ \\

Semantic novelty
& $-0.080 / -0.057$ & $+0.048 / +0.018$ \\
& $(.007 / .006)$ & $(.007 / .007)$ \\

Boundaryness
& $-0.018 / -0.010$ & $-0.001 / -0.001$ \\
& $(.006 / .005)$ & $(.008 / .007)$ \\

Branch tip
& $-0.002 / -0.0003$ & $+0.023 / +0.021$ \\
& $(.009 / .009)$ & $(.010 / .009)$ \\

Local persistence
& $-0.022 / +0.005$ & $+0.015 / -0.005$ \\
& $(.003 / .002)$ & $(.003 / .002)$ \\

Mean betweenness
& $+0.018 / +0.015$ & $-0.004 / +0.001$ \\
& $(.009 / .007)$ & $(.005 / .003)$ \\
\bottomrule
\end{tabular}
\end{table}

\bibliographystyle{IEEEtran}
\bibliography{references}

\end{document}